\documentclass[letterpaper]{article} 
\usepackage{aaai2027} 
\usepackage[hyphens]{url}  
\usepackage{graphicx} 
\usepackage{natbib}  
\usepackage{caption} 
\usepackage{algorithm}
\usepackage{algorithmic}
\usepackage{newfloat}
\usepackage{listings}
\DeclareCaptionStyle{ruled}{labelfont=normalfont,labelsep=colon,strut=off} 
\floatstyle{ruled}
\newfloat{listing}{tb}{lst}{}
\floatname{listing}{Listing}
\usepackage{booktabs}
\usepackage{amsmath}
\usepackage{amssymb}
\usepackage{bm}
\usepackage{makecell}

\usepackage{multirow}

\title{
StructGeo: Beyond Element Similarity via Scene Structure Consistency for
UAV-Satellite Geo-Localization}

\author{
    Xuhao Chen\textsuperscript{1,2},
    Zhiwei Wei\textsuperscript{3},
    Yuanben Zhang\textsuperscript{4},
    Mugen Peng\textsuperscript{1,2},
    Wenjia Xu\textsuperscript{1,2}\corresponding
}

\affiliations{
    \textsuperscript{1}State Key Laboratory of Networking and Switching Technology, Beijing University of Posts and Telecommunications\\
    \textsuperscript{2}Beijing Key Laboratory of Convergent Communications and Networking Technologies in LEO Satellite Systems\\
    \textsuperscript{3}School of Geographic Sciences, Hunan Normal University\\
    \textsuperscript{4}Aerospace Information Research Institute, Chinese Academy of Sciences\\
    \{xuhaochen111, pmg, xuwenjia\}@bupt.edu.cn, trentonwei@whu.edu.cn, zhangyb@aircas.ac.cn
}

\makeatletter
\let\StructGeoSavedMakeTitle\maketitle
\let\StructGeoSavedTitleBlock\@maketitle
\let\StructGeoSavedThanks\thanks
\newlength{\StructGeoOriginalTitleBox}
\newcommand{\StructGeoMakeAppendixTitle}{%
  \let\maketitle\StructGeoSavedMakeTitle
  \let\thanks\StructGeoSavedThanks
  \def\@maketitle{%
    \let\newcounter\@gobble
    \let\newsavebox\@gobble
    \let\newlength\@gobble
    \StructGeoSavedTitleBlock
  }%
  \setlength{\titlebox}{\StructGeoOriginalTitleBox}%
  \maketitle
}
\makeatother

\begin{document}

\maketitle

\begin{abstract}

UAV-satellite geo-localization casts the positioning of unmanned aerial vehicles (UAVs) as a retrieval problem, yet drastic view discrepancies make reliable cross-view representations difficult to learn. 
Existing methods mainly derive retrieval evidence from the discriminability of individual visual elements, whose appearances frequently recur across regions and thus remain ambiguous; we instead exploit their scene structure, which describes how local scene elements are arranged and provides more distinctive and view-robust cues. 
Based on this observation, we propose StructGeo, which localizes UAV images by learning scene structure and encouraging its consistency across views. StructGeo first models how local scene elements semantically interact and are spatially arranged, transforming isolated patches into relation-enhanced representations. 
It then aggregates these representations into compact structural components through prototypes shared by the two views, yielding comparable descriptors without any explicit local correspondence. Rather than aligning images only at the holistic level, StructGeo further encourages consistency between these structural components of matched UAV-satellite pairs, making it more robust to partial and repetitive scenes than conventional pairwise contrastive learning. Extensive experiments on GTA-UAV, XIAN-VisLoc, and University-1652 demonstrate that StructGeo consistently outperforms state-of-the-art methods, reducing the top-1 localization error (Dis@1) by 54.8\% over the best competitor on XIAN-VisLoc under the cross-area setting.
\end{abstract}

\begin{links}
    \link{Code}{https://github.com/IntelliSensing/StructGeo}
\end{links}

\section{Introduction}


UAV-satellite geo-localization aims to determine the geographic location of a UAV image by retrieving the corresponding satellite image from a large-scale database~\cite{workman2015wide}, and has become a fundamental capability for UAV applications such as autonomous navigation~\cite{sarlin2019coarse}, aerial surveillance~\cite{deng2026airlock+}, and emergency management~\cite{li2026towards} in GPS-denied environments.
However, UAV and satellite images exhibit drastic view discrepancies, which introduce severe scale variations, occlusions, and partial observations, making it difficult to learn robust retrieval representations for UAV-satellite geo-localization~\cite{lin2015learning, zhang2023cross, zhu2021vigor}.

\begin{figure*}[t]
    \centering
    \includegraphics[width=\textwidth]{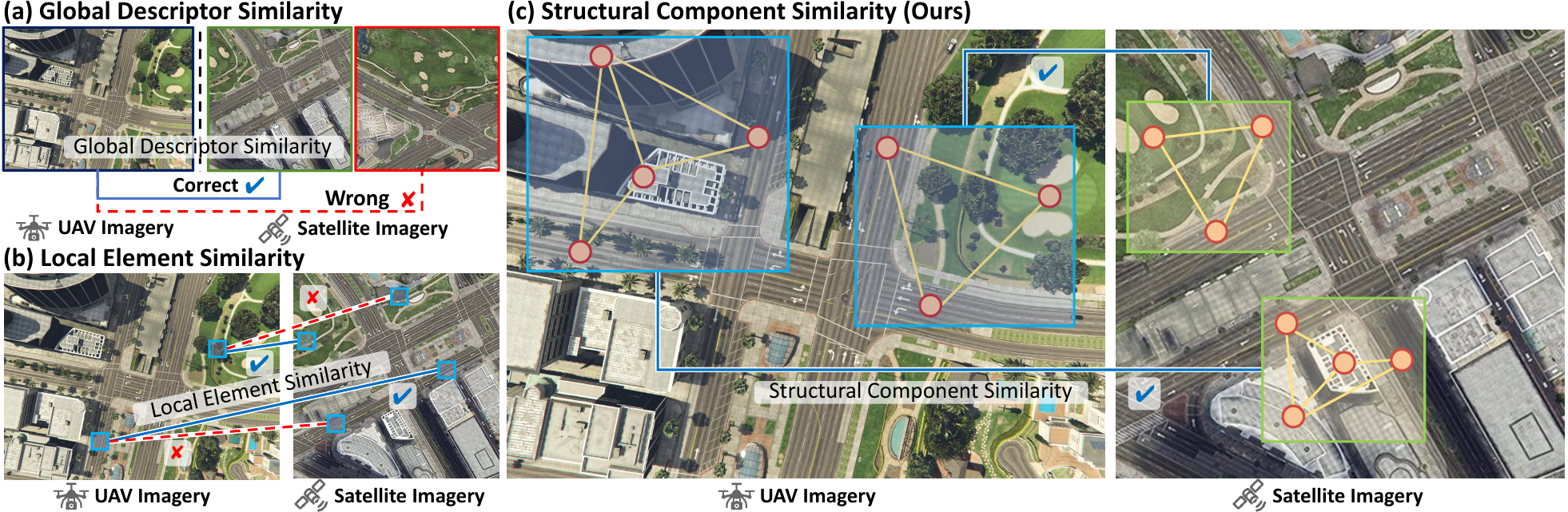}
     \caption{Motivation of StructGeo.
(a) Global descriptors may favor visually similar but incorrect candidates.
(b) Local elements yield ambiguous correspondences, whereas (c) StructGeo
organizes elements and relations into structural components for robust matching. Orange nodes and yellow edges denote local scene elements and
their semantic and spatial relations.}
    \label{fig:teaser}
\end{figure*}

To bridge this gap, existing methods learn discriminative visual representations along two lines, as shown in Fig.~\ref{fig:teaser} (a) and (b). The first learns global descriptors, embedding UAV and satellite images into a shared space via Siamese networks~\cite{lin2015learning,zheng2020university}, later strengthened by transformer backbones~\cite{zhu2022transgeo} and hard-negative sampling~\cite{deuser2023sample4geo}. However, compressing an image into a single vector dilutes fine-grained details and favors visually similar yet incorrect candidates once appearance shifts across views or regions. The second exploits distinctive local cues, partitioning images into parts~\cite{wang2021each,dai2021transformer}, reweighting informative elements~\cite{qiao2026offnadirloc}, or distilling view-invariant object concepts~\cite{zhang2026infogeo}, yet still relies on the presence and appearance of individual elements. Under drastic view changes, the same element often looks markedly different across views, while similar buildings, roads, and textures recur across different regions, rendering individual elements inherently ambiguous~\cite{torii2013visual}. This is further aggravated when a UAV image covers only a fragment of a satellite tile~\cite{ji2025game4loc,liu2026beyond}, leaving elements truncated or absent in the counterpart view~\cite{durgam2024cross}. To move beyond such element-level evidence, as illustrated in Fig.~\ref{fig:teaser} (c), we instead ground retrieval on how local scene elements are organized.

This perspective is motivated by the observation that geographic scenes are not merely collections of isolated elements, but organized systems where elements exhibit meaningful spatial and functional relationships. As shown in Fig.~\ref{fig:teaser} (c), the three buildings and surrounding road intersections are not isolated elements; their relative positions and spatial organization jointly form a distinctive scene structure that characterizes the commercial area. 
Unlike individual appearances applied in previous works that may be unstable under viewpoint changes and ambiguous due to geographic repetition, such scene structures capture location-specific organization patterns that are difficult to replicate across geographic areas and provide more robust cues for cross-view localization. However, exploiting scene structure for UAV-satellite geo-localization introduces three challenges.
First, scene structure is not directly available and needs to be built from local scene elements, capturing how a scene element semantically interacts with and is spatially arranged relative to others. Second, once built, these relations are scattered across hundreds of patches and, as a UAV image and its satellite counterpart share no correspondence at the patch level, are hard to compare across views, and thus need to be distilled into a compact structural representation comparable across views. Third, even in a shared representation space, structural consistency across views is not guaranteed and should be supervised without correspondence annotation at the patch or region level.

Based on the above thoughts, we propose \textbf{StructGeo}, which localizes UAV images by learning scene structure and encouraging its consistency across views 
through two successive representation modules coupled with a dedicated consistency objective. To explicitly build relations among local scene elements, \textbf{Semantic-Spatial Graph Reasoning (S$^2$Graph)} treats each patch token as a local scene element and models the semantic and spatial relations among them, turning isolated patches into relation-enhanced local representations. To obtain a compact and comparable representation, \textbf{Latent Structural Component Aggregation (LSCA)} aggregates these relational cues into latent structural components using prototypes shared by the two views, so that components associated with the same shared
prototype are comparable across views. To encourage this consistency, \textbf{Structural Component Consistency Learning (SCCL)} aligns the components of matched UAV-satellite pairs without relying on explicit local correspondence. The relation-enhanced local representations and structural components are finally combined with the global descriptor into a unified retrieval descriptor,  which jointly captures what a scene contains and how it is organized.

Our contributions can be summarized as follows:

\begin{itemize}

\item We revisit UAV-satellite geo-localization from a scene structure perspective, moving beyond the similarity of individual elements to how scene elements are organized.

\item We propose \textbf{StructGeo}, which encodes the semantic and spatial organization of local scene elements into compact latent structural components and encourages their consistency across views without explicit local correspondence.

\item We conduct extensive experiments on three UAV-satellite benchmarks. StructGeo achieves state-of-the-art performance across benchmarks, with especially strong generalization under cross-area settings, supporting the effectiveness of scene structure learning across regions.

\end{itemize}

\begin{figure*}[t]
    \centering
    \includegraphics[width=\textwidth]{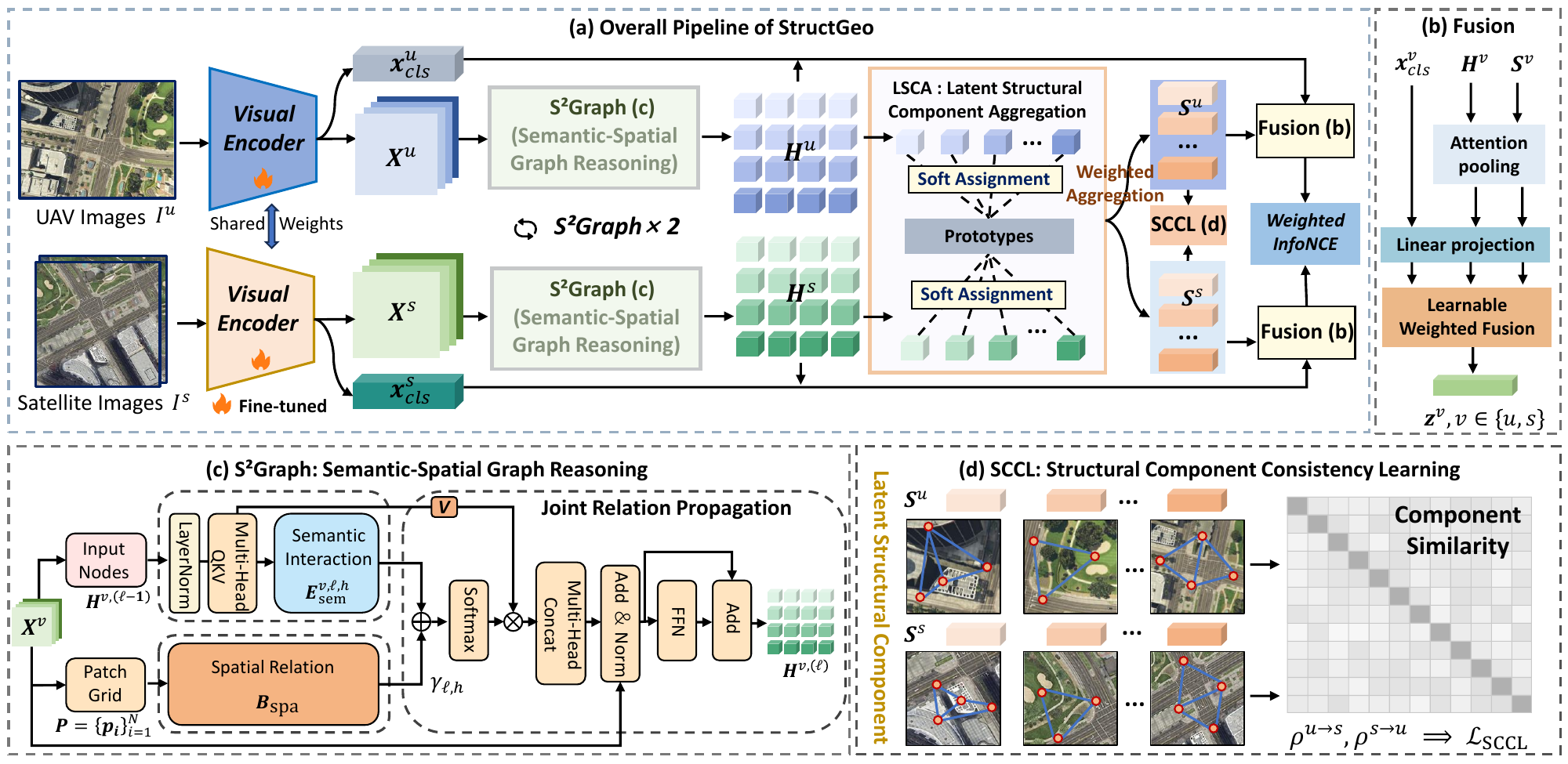}
    \caption{
(a) Overall pipeline of the proposed StructGeo framework.
(b) Fusion of the global descriptor, relation-enhanced local representations,
and latent structural components.
(c) Modeling and propagation of semantic interactions and spatial relations
in S$^2$Graph.
(d) Consistency learning between same-index structural components of matched
UAV-satellite images in SCCL.
}
    \label{fig:framework}
\end{figure*}

\section{Related Work}

\subsection{Global Descriptor-Based Geo-Localization}
UAV-satellite geo-localization is typically cast as a cross-view retrieval problem, where a global descriptor summarizes each image for large-scale matching. Early works focused on learning view-invariant embeddings with Siamese networks~\cite{liu2019lending,shi2019spatial} and aim to reduce cross-view geometric ambiguity.
Subsequent studies pursued more discriminative representations. 
Transformer-based approaches~\cite{zhu2022transgeo} enhance long-range dependencies, 
and Sample4Geo~\cite{deuser2023sample4geo} strengthens discrimination through hard-negative contrastive learning. Recent efforts further target practical deployment. 
Visual foundation models provide transferable representations~\cite{lu2024towards,izquierdo2024optimal}, and Game4Loc~\cite{ji2025game4loc} introduces contrastive learning to handle partially matched UAV-satellite pairs.

\subsection{Local Feature-Based Geo-Localization}
To move beyond holistic embeddings, another line derives retrieval evidence from discriminative local features. Early part-based methods divide feature maps into regions to mine fine-grained local patterns~\cite{wang2021each,dai2021transformer}.
Recent studies emphasize the reliability of local cues, e.g., OffNadirLoc~\cite{qiao2026offnadirloc} dynamically suppresses occluded or geometrically distorted regions so retrieval focuses on local cues under large off-nadir views; InfoGeo~\cite{zhang2026infogeo} distills view-invariant object concepts and reasons over their semantic similarity. Explicit feature matching~\cite{sarlin2020superglue} offers fine-grained correspondence, yet becomes fragile when drastic view discrepancies reorganize scene content. These methods either select individual elements or model only concept-level relations, leaving the underlying scene structure underexplored. Instead, our StructGeo exploits scene structure as a retrieval cue by modeling how elements are interacted with and organized, avoiding explicit cross-view correspondence that becomes unreliable under drastic viewpoint changes.

\section{Method}
An overview of \textbf{StructGeo} is given in Fig.~\ref{fig:framework} (a).
StructGeo adopts a Siamese architecture~\cite{bromley1993signature} with a shared visual encoder to extract
global and patch representations, upon which scene structure is progressively
learned through two successive representation modules and one consistency
objective: (1) \textbf{Semantic-Spatial Graph Reasoning (S$^2$Graph)}, which models
semantic interactions and spatial structure among local scene elements;
(2) \textbf{Latent Structural Component Aggregation (LSCA)}, which employs shared
learnable prototypes to organize distributed relational cues into compact latent
structural components; and (3) \textbf{Structural Component Consistency Learning
(SCCL)}, which promotes the consistency of latent structural components across
views without requiring patch- or region-level correspondence. Finally, the global
descriptor, the relation-enhanced local representations, and the latent structural
components are fused into a unified retrieval descriptor for cosine-similarity
retrieval.

\subsection{Semantic-Spatial Graph Reasoning (S$^2$Graph)}

S$^2$Graph aims to transform individual patch representations into relation-enhanced local representations by explicitly modeling how local scene elements interact and organize, as illustrated in Fig.~\ref{fig:framework} (c). 
S$^2$Graph treats each patch token as a local scene element and constructs
a structural graph.
Unlike Vision GNN~\cite{han2022vision}, which links patches
purely by feature similarity, S$^2$Graph characterizes the relations among local
scene elements by both \textbf{semantic interactions} and \textbf{spatial
relations}, which are then integrated through \textbf{relation propagation}. We
stack two S$^2$Graph layers, so that the second re-infers relations from the
representations produced by the first.
Formally, given an input image $I^{v}$, where $v\in\{u,s\}$ denotes the UAV or satellite view, the shared visual encoder $\mathcal{E}(\cdot)$ extracts a global class token and patch tokens as
\begin{equation}
\bm{x}_{\mathrm{cls}}^{v}, \bm{X}^{v}
=
\mathcal{E}(I^{v}),
\end{equation}
where $\bm{x}_{\mathrm{cls}}^{v}\in\mathbb{R}^{D}$ serves as the global descriptor and $\bm{X}^{v}=\{\bm{x}_{i}^{v}\}_{i=1}^{N}\in\mathbb{R}^{N\times D}$ contains $N=H'\times W'$ patch tokens, each with dimension $D$. We initialize the graph nodes as $\bm{H}^{v,(0)}=\bm{X}^{v}$, and semantic interaction, spatial relation, and relation propagation are described below.

\noindent\textbf{Semantic Interaction Modeling.}
Semantic interactions quantify how strongly one scene element should aggregate context from another, e.g., a building patch gathering context from the roads it adjoins. A direct similarity between original patch embeddings mainly reflects appearance-level similarity and cannot capture task-specific relational cues. Therefore, S$^2$Graph learns to infer semantic interactions dynamically from the current node representations.


Specifically, inspired by the attention mechanism ~\cite{vaswani2017attention}, we project node
representations into query, key, and value spaces, where query-key
compatibility determines the semantic interaction strength between node
pairs, and value provides the information to be propagated. For the
$\ell$-th S$^2$Graph layer, where $\ell\in\{1,2\}$, the input node
representations are first normalized to stabilize feature distributions and
then projected into these three spaces. Concretely, the query, key, and
value are obtained as
\begin{equation}
\left[
\bm{Q}^{v,\ell}
\,\|\,
\bm{K}^{v,\ell}
\,\|\,
\bm{V}^{v,\ell}
\right]
=
\operatorname{LN}^{\ell}\!\left(\bm{H}^{v,(\ell-1)}\right)
\bm{W}_{qkv}^{\ell},
\label{eq:pgc_qkv}
\end{equation}
where $\operatorname{LN}^{\ell}(\cdot)$ is layer normalization, $\bm{W}_{qkv}^{\ell}\in\mathbb{R}^{D\times 3D}$ is a learnable projection matrix, and $\|$ denotes concatenation along the feature dimension. Linear-layer bias terms are omitted for simplicity.

The projected representations are then reshaped into $M$ parallel heads following the multi-head design~\cite{vaswani2017attention}. For the $h$-th head, where $h\in\{1,\ldots,M\}$, we denote the corresponding representations by $\bm{Q}^{v,\ell,h}$, $\bm{K}^{v,\ell,h}$, and $\bm{V}^{v,\ell,h}$, each belonging to $\mathbb{R}^{N\times d_h}$, with $d_h=D/M$. The semantic interactions between the projected queries and keys are then computed as
\begin{equation}
\bm{E}_{\mathrm{sem}}^{v,\ell,h}
=
\frac{
\bm{Q}^{v,\ell,h}
\left(
\bm{K}^{v,\ell,h}
\right)^{\top}
}{
\sqrt{d_h}
}
\in\mathbb{R}^{N\times N}.
\label{eq:pgc_visual_relation}
\end{equation}
Its $(i,j)$-th entry, $e_{\mathrm{sem},ij}^{v,\ell,h}$, measures the semantic interaction strength between target node $i$ and source node $j$, where a larger value indicates that node $j$ is more relevant for updating the representation of node $i$.

\noindent\textbf{Spatial Relation Modeling.}
Spatial relations aim to capture the spatial structure among local scene elements, providing structural context complementary to semantic interactions. Specifically, we construct a spatial prior based on the relative positions of patches in the 2D image grid, in a similar spirit to relative position biases~\cite{shaw2018self}, where the relative distances between patches encode the spatial structure and serve as a soft constraint for later relation propagation.

Let $\bm{p}_{i}=(r_i,c_i)^{\top}\in\mathbb{R}^{2}$ denote the coordinate
of the $i$-th patch, where $r_i$ and $c_i$ are its row and column
indices on the $H'\times W'$ patch grid. The normalized spatial bias
between nodes $i$ and $j$ is defined as
\begin{equation}
\begin{aligned}
b_{\mathrm{spa},ij}
&=
-
\frac{
\left\|
\bm{p}_{i}-\bm{p}_{j}
\right\|_{2}
}{
\displaystyle
\max_{a,b}
\left\|
\bm{p}_{a}-\bm{p}_{b}
\right\|_{2}
},\\
\bm{B}_{\mathrm{spa}}
&=
\left[
b_{\mathrm{spa},ij}
\right]_{i,j=1}^{N}
\in\mathbb{R}^{N\times N}.
\end{aligned}
\label{eq:pgc_spatial_relation}
\end{equation}
Since $b_{\mathrm{spa},ij}\in[-1,0]$, spatially close nodes receive
a bias near zero, whereas distant nodes receive a larger negative
penalty. The spatial bias matrix $\bm{B}_{\mathrm{spa}}$ depends
only on the patch-grid geometry and is therefore shared across images
and reused in both S$^2$Graph layers.


\noindent\textbf{Joint Relation Propagation.}
Joint relation propagation aims to produce relation-enhanced local representations by integrating semantic interactions and spatial relations, where each local element is updated according to both its semantic dependencies and spatial structure.
Unlike positional encoding that modifies node features, we inject the spatial bias $\bm{B}_{\mathrm{spa}}$ into the relation inference process, so that spatial proximity modulates how strongly local scene elements communicate without altering the content being propagated.

Specifically, we integrate the two complementary relations at the attention-logit level to derive the joint semantic and spatial affinities as
\begin{equation}
\bm{A}^{v,\ell,h}
=
\operatorname{Softmax}_{j}
\left(
\bm{E}_{\mathrm{sem}}^{v,\ell,h}
+
\gamma_{\ell,h}\bm{B}_{\mathrm{spa}}
\right)
\in\mathbb{R}^{N\times N},
\label{eq:pgc_joint_relation}
\end{equation}

\noindent where $\bm{A}^{v,\ell,h}$ represents the normalized affinities among local scene elements. Because different scene structures may exhibit different spatial dependencies, we draw inspiration from the per-head positional bias designs in vision transformers~\cite{liu2021swin} and equip each attention head with an adaptive spatial sensitivity, defined as
\begin{equation}
\gamma_{\ell,h}
=
\operatorname{softplus}(\theta_{\ell,h})>0,
\label{eq:spatial_scale}
\end{equation}
where $\theta_{\ell,h}$ is a learnable scalar.

Based on these affinities, each local element aggregates contextual information from all other elements~\cite{gilmer2017neural}, where the value features are aggregated with weights $\bm{A}^{v,\ell,h}$, and the outputs of the $M$ heads are then concatenated and projected back to dimension $D$. The aggregated features are added to the input representations~\cite{he2016deep} and refined by a feed-forward network, producing the updated representations $\bm{H}^{v,(\ell)}$. After the two rounds of S$^2$Graph updates, the final output is normalized to obtain the relation-enhanced local representations, given by
\begin{equation}
\bm{H}^{v}
=
[
\bm{h}_{1}^{v},
\ldots,
\bm{h}_{N}^{v}
]^{\top}
\in\mathbb{R}^{N\times D},
\end{equation}
which are subsequently fed into LSCA.

\subsection{Latent Structural Component Aggregation (LSCA)}
\label{sec:sca}
LSCA aims to aggregate the relation-enhanced local representations into a set of compact latent structural components, as shown in Fig.~\ref{fig:framework} (a), as these relational cues remain scattered across numerous patches and are difficult to compare directly between UAV and satellite observations. To this end, LSCA employs learnable prototypes shared by UAV and satellite views. Instead of encoding predefined semantic categories, each prototype serves as an anchor that captures recurring organization patterns among local scene elements.

Given the relation-enhanced local representations $\bm{H}^{v}\in\mathbb{R}^{N\times D}$ of view $v\in\{u,s\}$, we first project them into a component embedding space as
\begin{equation}
\bm{U}^{v}
=
\psi
\left(
\bm{H}^{v}
\right)
=
\left[
\bm{u}_{1}^{v},
\ldots,
\bm{u}_{N}^{v}
\right]^{\top}
\in\mathbb{R}^{N\times D_c},
\label{eq:sca_projection}
\end{equation}
where $\psi(\cdot)$ is a linear projection layer and $D_c$ denotes the component embedding dimension.

We then introduce $K$ learnable prototypes,
\begin{equation}
\bm{\Pi}
=
\left[
\bm{\pi}_{1},
\ldots,
\bm{\pi}_{K}
\right]^{\top}
\in\mathbb{R}^{K\times D_c},
\label{eq:sca_prototypes}
\end{equation}
which are shared by the UAV and satellite branches, enabling them to organize relational cues in a unified structural space.

For the $i$-th projected relational representation and the $k$-th prototype, we determine their correspondence based on the cosine similarity. Since a local element may exhibit affinities with multiple prototypes, we adopt soft assignment~\cite{arandjelovic2016netvlad} instead of hard assignment, allowing each element to contribute to multiple structural components and keeping the components stable under cross-view variations. The assignment weight is computed as
\begin{equation}
\omega_{ik}^{v}
=
\frac{
\exp
\left(
\bar{\bm{u}}_{i}^{v\top}
\bar{\bm{\pi}}_{k}
/\tau_c
\right)
}{
\sum_{q=1}^{K}
\exp
\left(
\bar{\bm{u}}_{i}^{v\top}
\bar{\bm{\pi}}_{q}
/\tau_c
\right)
},
\label{eq:sca_assignment}
\end{equation}

\noindent where
$\bar{\bm{u}}_{i}^{v}
=
\bm{u}_{i}^{v}/\|\bm{u}_{i}^{v}\|_{2}$
and
$\bar{\bm{\pi}}_{k}
=
\bm{\pi}_{k}/\|\bm{\pi}_{k}\|_{2}$
denote $\ell_2$-normalized embeddings, and $\tau_c$ is the temperature that controls the sharpness of the assignment distribution.
Based on the assignment, the $k$-th structural component can then be formed by weighted aggregation as
\begin{equation}
\bm{s}_{k}^{v}
=
\operatorname{Norm}\!\left(
\frac{\sum_{i=1}^{N}\omega_{ik}^{v}\bar{\bm{u}}_{i}^{v}}
     {\sum_{i=1}^{N}\omega_{ik}^{v}+\varepsilon}
\right),
\label{eq:sca_aggregation}
\end{equation}

\noindent where $\operatorname{Norm}(\cdot)$ denotes $\ell_2$ normalization and $\varepsilon$ is a small constant for numerical stability. In this way, each structural component summarizes the relational cues of the current image around a shared anchor, and components with the same index are thus directly comparable across views, which we stack as $\bm{S}^{v}\in\mathbb{R}^{K\times D_c}$.


Since each relation-enhanced local representation $\bm{h}_{i}^{v}$ has already encoded semantic and spatial relations through S$^2$Graph, each latent structural component summarizes both the visual content of its contributing patches and the relational structure among them. LSCA thus converts distributed patch-level relational cues into compact structural components, and with the prototypes shared across the two views, corresponding components can be compared without explicit local correspondence.
\begin{table*}[t]
\centering

{%
\small

\begin{tabular}{lccccc|ccccc}
\toprule
\multicolumn{1}{c}{\multirow{2}{*}{Method}}
& \multicolumn{5}{c|}{Cross-area}
& \multicolumn{5}{c}{Same-area} \\
\cmidrule(lr){2-6}
\cmidrule(lr){7-11}
& R@1$\uparrow$
& R@5$\uparrow$
& AP$\uparrow$
& SDM@3$\uparrow$
& Dis@1$\downarrow$
& R@1$\uparrow$
& R@5$\uparrow$
& AP$\uparrow$
& SDM@3$\uparrow$
& Dis@1$\downarrow$ \\
\midrule

TransGeo~\shortcite{zhu2022transgeo}
& 36.71 & 59.92 & 46.53 & 71.13 & 532.65
& 65.34 & 90.48 & 75.76 & 87.25 & 203.28 \\

Sample4Geo~\shortcite{deuser2023sample4geo}
& 45.72 & 69.68 & 54.48 & 73.84 & 457.89
& 69.80 & 94.56 & 78.73 & \textbf{89.19} & 161.20 \\

SelaVPR~\shortcite{lu2024towards}
& 18.26 & 40.41 & 29.80 & 59.78 & 816.93
& 55.13 & 86.62 & 63.24 & 87.51 & 267.07 \\

SALAD~\shortcite{izquierdo2024optimal}
& 29.12 & 58.02 & 41.86 & 66.92 & 606.15
& 59.63 & 88.98 & 65.70 & 87.76 & 244.17 \\

Game4Loc~\shortcite{ji2025game4loc}
& 55.91 & 81.07 & 66.56
& \underline{76.35} & \underline{342.05}
& \underline{84.95} & \underline{97.59}
& \underline{90.15} & 88.03 & \underline{149.07} \\

PAUL~\shortcite{li2026paul}
& \underline{61.21} & \underline{83.59}
& \underline{70.66} & 72.06 & 421.12
& 73.55 & 91.17 & 81.28 & 79.41 & 402.16 \\

InfoGeo$^{*}$~\shortcite{zhang2026infogeo}
& 57.90 & -- & 67.88 & 71.18 & 416.75
& -- & -- & -- & -- & -- \\

InfoGeo~\shortcite{zhang2026infogeo}
& 56.43 & 82.73 & 67.43 & 74.93 & 375.17
& 74.32 & 94.95 & 83.39 & 87.07 & 198.26 \\

\midrule

\textbf{StructGeo (Ours)}
& \textbf{65.80}
& \textbf{89.43}
& \textbf{75.87}
& \textbf{80.11}
& \textbf{253.03}
& \textbf{89.75}
& \textbf{98.75}
& \textbf{93.83}
& \underline{89.01}
& \textbf{116.58} \\

\bottomrule
\end{tabular}
}

\caption{Comparison with state-of-the-art methods on
GTA-UAV~\cite{ji2025game4loc} under cross- and same-area settings.
Dis@1 is reported in meters. Best results are highlighted in bold,
and second-best results are underlined. InfoGeo$^{*}$ denotes the
originally reported results evaluated on positive pairs only, whereas
InfoGeo denotes our reproduction using the official code under the
GTA-UAV partial-matching protocol.}
\label{tab:gta_results}
\end{table*}
\subsection{Structural Component Consistency Learning (SCCL)}
\label{sec:sccl}


LSCA maps UAV and satellite observations into a shared component space through
common prototypes, but the resulting components are not explicitly encouraged
to preserve cross-view structural consistency. SCCL therefore introduces a
component-level contrastive objective, where components associated with the
same prototype from matched UAV-satellite pairs are treated as positives,
while other components serve as negatives, depicted in Fig.~\ref{fig:framework} (d).

For a mini-batch of $B$ UAV-satellite samples, let
$\bm{S}_{b}^{v}
=
[\bm{s}_{b,1}^{v},\ldots,\bm{s}_{b,K}^{v}]^{\top}$
denote the normalized structural components of image $b$ from view
$v\in\{u,s\}$.

In real-world UAV-satellite geo-localization, a UAV image may correspond
to multiple satellite tiles due to partial spatial overlap. Therefore,
rather than assuming one-to-one positive pairs, we introduce an overlap-based
supervision matrix
$\bm{W}=[w_{bc}]\in[0,1]^{B\times B}$, where $w_{bc}$ indicates the overlap
ratio between UAV image $b$ and satellite image $c$. Under one-to-one
annotations, $\bm{W}$ reduces to an identity matrix, while under partial
matching it provides soft positive weights for multiple valid satellite
counterparts. The normalized positive weights are computed as


\begin{equation}
\mu_{bc}
=
\frac{
w_{bc}
}{
\sum_{t=1}^{B}w_{bt}+\varepsilon
},
\label{eq:sccl_pair_weight}
\end{equation}
\noindent where $\varepsilon$ is a small constant for numerical stability.

The similarity between the $k$-th UAV component of image $b$ and the
$r$-th satellite component of image $c$ is computed as
\begin{equation}
\rho_{bk,cr}^{u\rightarrow s}
=
\frac{
(\bm{s}_{b,k}^{u})^{\top}
\bm{s}_{c,r}^{s}
}{
\tau_{\mathrm{sc}}
},
\label{eq:sccl_similarity}
\end{equation}
where $\tau_{\mathrm{sc}}$ is the temperature parameter that controls the
sharpness of the similarity distribution. Since all
structural components are $\ell_2$-normalized, the similarity is
equivalent to cosine similarity.

The UAV-to-satellite contrastive objective is defined as
\begin{equation}
\mathcal{L}_{u\rightarrow s}^{\mathrm{SCCL}}
=
-\frac{1}{BK}
\sum_{b=1}^{B}\sum_{k=1}^{K}
\log
\frac{
\sum_{c=1}^{B}\mu_{bc}
\exp(\rho_{bk,ck}^{u\rightarrow s})
}{
\sum_{c=1}^{B}\sum_{r=1}^{K}
\exp(\rho_{bk,cr}^{u\rightarrow s})
}.
\label{eq:sccl_u2s}
\end{equation}
The reverse satellite-to-UAV objective $\mathcal{L}_{s\rightarrow u}^{\mathrm{SCCL}}$ is defined symmetrically, with the pair weights normalized over the UAV dimension ($\mu'_{cb} = w_{bc}\big/\big(\sum_{t=1}^{B} w_{tc}+\varepsilon\big)$). The overall SCCL loss is given by
\begin{equation}
\mathcal{L}_{\mathrm{SCCL}}
=
\frac{1}{2}
(
\mathcal{L}_{u\rightarrow s}^{\mathrm{SCCL}}
+
\mathcal{L}_{s\rightarrow u}^{\mathrm{SCCL}}
)
+
\mathcal{L}_{\mathrm{reg}},
\label{eq:sccl_total}
\end{equation}
where $\mathcal{L}_{\mathrm{reg}}$ prevents degenerate assignments and consists of three terms, a component-usage balance term that keeps prototypes evenly utilized across the batch, a low-entropy assignment term that sharpens each patch-to-prototype assignment, and a prototype-diversity term that decorrelates prototypes to avoid collapse; their exact formulations are given in Appendix.

\subsection{Retrieval Representation and Overall Objective}

For each view $v\in\{u,s\}$, the unified retrieval descriptor
combines complementary evidence from the three stages of StructGeo, as summarized in Fig.~\ref{fig:framework} (b),
namely the global descriptor $\bm{x}_{\mathrm{cls}}^{v}$, the
relation-enhanced local representations $\bm{H}^{v}$, and the latent
structural components $\bm{S}^{v}$. Specifically, the global feature
$\bm{f}_{\mathrm{G}}^{v}$ is obtained by linear projection of
$\bm{x}_{\mathrm{cls}}^{v}$, while the local feature
$\bm{f}_{\mathrm{L}}^{v}$ and structural component feature
$\bm{f}_{\mathrm{C}}^{v}$ are obtained by attention pooling over
$\bm{H}^{v}$ and $\bm{S}^{v}$, respectively. They are then
mapped into a common embedding space using a view-shared fusion head
and fused as
\begin{equation}
\bm{z}^{v}
=
\operatorname{Norm}
\left(
\beta_{\mathrm{G}}\bm{f}_{\mathrm{G}}^{v}
+
\beta_{\mathrm{L}}\bm{f}_{\mathrm{L}}^{v}
+
\beta_{\mathrm{C}}\bm{f}_{\mathrm{C}}^{v}
\right),
\label{eq:retrieval_descriptor}
\end{equation}
where $\beta_{\mathrm{G}}$, $\beta_{\mathrm{L}}$, and
$\beta_{\mathrm{C}}$ are view-shared learnable weights normalized by
a softmax; the architecture of the fusion head is detailed in Appendix.

The unified retrieval descriptor is optimized by combining the image-level retrieval objective with the proposed component-level consistency objective. We employ Weighted InfoNCE~\cite{ji2025game4loc}, which weighs positive pairs by their annotated spatial overlap, to learn discriminative cross-view descriptors, while SCCL encourages matched UAV-satellite pairs to maintain consistent structural components. The overall training objective is:
\begin{equation}
\mathcal{L}
=
\mathcal{L}_{\mathrm{WInfoNCE}}
+
\lambda_{\mathrm{SCCL}}
\mathcal{L}_{\mathrm{SCCL}},
\label{eq:overall_objective}
\end{equation}
where $\lambda_{\mathrm{SCCL}}$ balances the two objectives.


\section{Experiments}


In this section, we first describe the experimental setup, then compare
StructGeo with state-of-the-art methods on three benchmarks, and finally
validate each component with ablation studies and visualization analyses.

\begin{table}[t]
\centering

{%
\small

\begin{tabular}{lccc}
\toprule
\multicolumn{1}{c}{Method}
& R@1$\uparrow$
& AP$\uparrow$
& Dis@1$\downarrow$ \\
\midrule

\multicolumn{4}{c}{Cross-area} \\
\midrule

DenseUAV~\shortcite{dai2023vision}
& 26.94 & 18.00 & 1807.58 \\

Sample4Geo~\shortcite{deuser2023sample4geo}
& 24.60 & 22.75 & 1643.54 \\

UCVL~\shortcite{bi2026uav}
& \underline{55.89}
& \underline{45.08}
& \underline{632.05} \\

InfoGeo~\shortcite{zhang2026infogeo}
& 44.86 & 42.41 & 724.07 \\

\textbf{StructGeo (Ours)}
& \textbf{81.76}
& \textbf{66.35}
& \textbf{285.42} \\

\midrule
\multicolumn{4}{c}{Same-area} \\
\midrule

DenseUAV~\shortcite{dai2023vision}
& 39.01 & 38.32 & 1849.72 \\

Sample4Geo~\shortcite{deuser2023sample4geo}
& 68.44
& \underline{72.71}
& 428.70 \\

UCVL~\shortcite{bi2026uav}
& \underline{74.14}
& 71.90
& \underline{216.49} \\

InfoGeo~\shortcite{zhang2026infogeo}
& 65.76 & 70.63 & 401.75 \\

\textbf{StructGeo (Ours)}
& \textbf{76.23}
& \textbf{77.98}
& \textbf{175.66} \\

\bottomrule
\end{tabular}
}

\caption{Comparison with state-of-the-art methods on
XIAN-VisLoc~\cite{bi2026uav} under cross- and same-area settings.
Dis@1 is reported in meters. Best results are highlighted in bold,
and second-best results are underlined.}
\label{tab:xian_results}
\end{table}
\begin{table}[t]
\centering

{%
\small

\begin{tabular}{lcccc}
\toprule
\multicolumn{1}{c}{\multirow{2}{*}{Method}}
& \multicolumn{2}{c}{U$\rightarrow$S}
& \multicolumn{2}{c}{S$\rightarrow$U} \\
\cmidrule(lr){2-3}
\cmidrule(lr){4-5}
& R@1$\uparrow$
& AP$\uparrow$
& R@1$\uparrow$
& AP$\uparrow$ \\
\midrule

University-1652~\shortcite{zheng2020university}
& 58.49 & 63.31 & 71.18 & 58.74 \\

LPN~\shortcite{wang2021each}
& 77.71 & 80.80 & 90.30 & 78.78 \\

FSRA~\shortcite{dai2021transformer}
& 85.50 & 87.53 & 89.73 & 84.94 \\

Sample4Geo~\shortcite{deuser2023sample4geo}
& 92.65 & 93.81 & 95.14 & 91.39 \\

MEAN~\shortcite{chen2025multi}
& 93.55 & 94.53 & \underline{96.01} & 92.08 \\

UniABG~\shortcite{chen2026uniabg}
& \underline{93.62}
& \underline{94.61}
& 95.43
& \underline{93.29} \\

\midrule

\textbf{StructGeo (Ours)}
& \textbf{94.75}
& \textbf{95.62}
& \textbf{96.29}
& \textbf{94.06} \\

\bottomrule
\end{tabular}
}

\caption{Comparison with state-of-the-art methods on
University-1652~\cite{zheng2020university}.
Best results are in bold, and second-best results are underlined.}
\label{tab:u1652_results}
\end{table}
\subsection{Datasets and Experimental Settings}


\noindent\textbf{Datasets and Metrics.}
We evaluate StructGeo on three widely used UAV-satellite geo-localization benchmarks:
GTA-UAV~\cite{ji2025game4loc}, XIAN-VisLoc~\cite{bi2026uav}, and
University-1652~\cite{zheng2020university}. Following standard protocols,
GTA-UAV and XIAN-VisLoc are evaluated under cross- and same-area settings, while
University-1652 evaluates UAV-to-satellite (U$\rightarrow$S) and
satellite-to-UAV (S$\rightarrow$U) retrieval. On XIAN-VisLoc, all methods are
trained under the AMS+CMS protocol and evaluated on AMS alone.
We report R@1, R@5, AP, SDM@3, and Dis@1 for GTA-UAV, R@1, AP, and Dis@1 for
XIAN-VisLoc, and R@1 and AP for University-1652, where SDM@3 is a distance-weighted top-3 score and Dis@1 the top-1 distance error in meters. Dataset and metric details are provided in Appendix.

\noindent\textbf{Implementation Details.}
Our method is implemented in PyTorch and trained on two NVIDIA RTX 4090 GPUs. We adopt the pretrained DINOv3 ViT-B/16~\cite{simeoni2025dinov3} as the backbone, fine-tuned end-to-end with $384\times384$ inputs ($N{=}576$ patch tokens). S$^2$Graph uses two layers with four attention heads; LSCA uses $K{=}16$ prototypes with $D_c{=}128$, and the unified retrieval descriptor is 512-dimensional. All models are trained for 25 epochs by AdamW with a batch size of 128 and an initial learning rate of $5\times10^{-5}$ under cosine decay.  Additional implementation details, sensitivity analyses on the number of prototypes $K$ and the loss weight $\lambda_{\mathrm{SCCL}}$, and an efficiency analysis are provided in Appendix.
\begin{table}[t]
\centering

{%
\small
\setlength{\tabcolsep}{1mm}

\begin{tabular}{@{}lccccc@{}}
\toprule
Variant
& R@1$\uparrow$
& R@5$\uparrow$
& AP$\uparrow$
& SDM@3$\uparrow$
& Dis@1$\downarrow$ \\
\midrule

\multicolumn{6}{c}{Component Ablation} \\
\midrule

Baseline
& 58.60 & 84.43 & 69.63 & 78.55 & 319.14 \\

+ Raw Patch
& 56.53 & 83.09 & 67.91 & 78.24 & 324.59 \\

+ S$^2$Graph
& 62.52 & 87.05 & 72.94 & 79.50 & 271.39 \\

+ S$^2$Graph + LSCA
& 64.09 & 87.51 & 74.11 & 79.73 & 267.45 \\

Full  Model
& \textbf{65.80}
& \textbf{89.43}
& \textbf{75.87}
& \textbf{80.11}
& \textbf{253.03} \\

\midrule
\multicolumn{6}{c}{Relation Modeling in S$^2$Graph} \\
\midrule

Semantic Only
& 62.93 & 88.31 & 73.60 & 79.77 & 276.79 \\

Spatial Only
& 58.89 & 84.87 & 69.85 & 74.93 & 294.98 \\

Semantic + Spatial
& \textbf{65.80}
& \textbf{89.43}
& \textbf{75.87}
& \textbf{80.11}
& \textbf{253.03} \\

\bottomrule
\end{tabular}
}

\caption{Ablation studies of the proposed components and relation modeling in the GTA-UAV cross-area setting. Best results are highlighted in bold. All variants use the \mbox{DINOv3} backbone; the baseline follows the Game4Loc training pipeline and retrieves using only the class token.}
\label{tab:ablation}
\end{table}
\subsection{Comparison with State-of-the-Art Methods}
We compare StructGeo with state-of-the-art methods on the three benchmarks
introduced above. Detailed per-dataset comparisons are provided in Appendix.

\noindent\textbf{GTA-UAV.}
As shown in Tab.~\ref{tab:gta_results}, StructGeo ranks first on all five
cross-area metrics, surpassing the previous best by $+4.59\%$ R@1 and $+5.21\%$
AP while reducing Dis@1 by $89.02$\,m. The same-area setting shows a
consistent trend, where it leads on four of the five metrics with $89.75\%$ R@1
($+4.80\%$) and the lowest Dis@1 of $116.58$\,m.

\noindent\textbf{XIAN-VisLoc.}
The advantage becomes far more pronounced on this real-world benchmark
(Tab.~\ref{tab:xian_results}). Under the cross-area setting, StructGeo raises
R@1 from $55.89\%$ to $81.76\%$ and AP from $45.08\%$ to $66.35\%$, while
cutting Dis@1 by $54.8\%$ (346.63 m). It likewise attains the top
score on every same-area metric, reducing Dis@1 to $175.66$\,m.

\noindent\textbf{University-1652.}
This benchmark (Tab.~\ref{tab:u1652_results}) is close to saturation, with recent methods already exceeding
$93\%$ R@1. StructGeo nonetheless achieves the best performance in both
directions, reaching $94.75\%$ R@1 and $95.62\%$ AP on U$\rightarrow$S and
$96.29\%$ R@1 and $94.06\%$ AP on S$\rightarrow$U, indicating that
modeling scene structure still helps in the well-aligned regime where
appearance cues alone are already sufficient.
\subsection{Ablation Studies}
We conduct ablation studies and visualization analyses on the GTA-UAV
cross-area setting, which features substantial geographic variations and partial observations. Additional backbone ablation, component visualizations, and
top-3 retrieval comparisons are provided in Appendix.

\noindent\textbf{Effect of the Proposed Components.}
As shown in the upper part of Tab.~\ref{tab:ablation}, appending raw patch
features degrades the baseline ($58.60\%\rightarrow56.53\%$ R@1), showing that
local scene elements help only once their organization is modeled. S$^2$Graph
gives the largest gain ($+3.92\%$ R@1, $-47.75$\,m Dis@1), while LSCA adds
$+1.57\%$ R@1 with little change in Dis@1, consistent with its role of making
relational cues comparable across views rather than adding new information.
SCCL further contributes $+1.71\%$ R@1 at no inference cost, and the full model improves the baseline by +7.20\% R@1 and reduces Dis@1 by 66.11\,m. These results
verify the effectiveness of all proposed components.

\begin{figure}[t]
    \centering
    \includegraphics[width=\columnwidth]{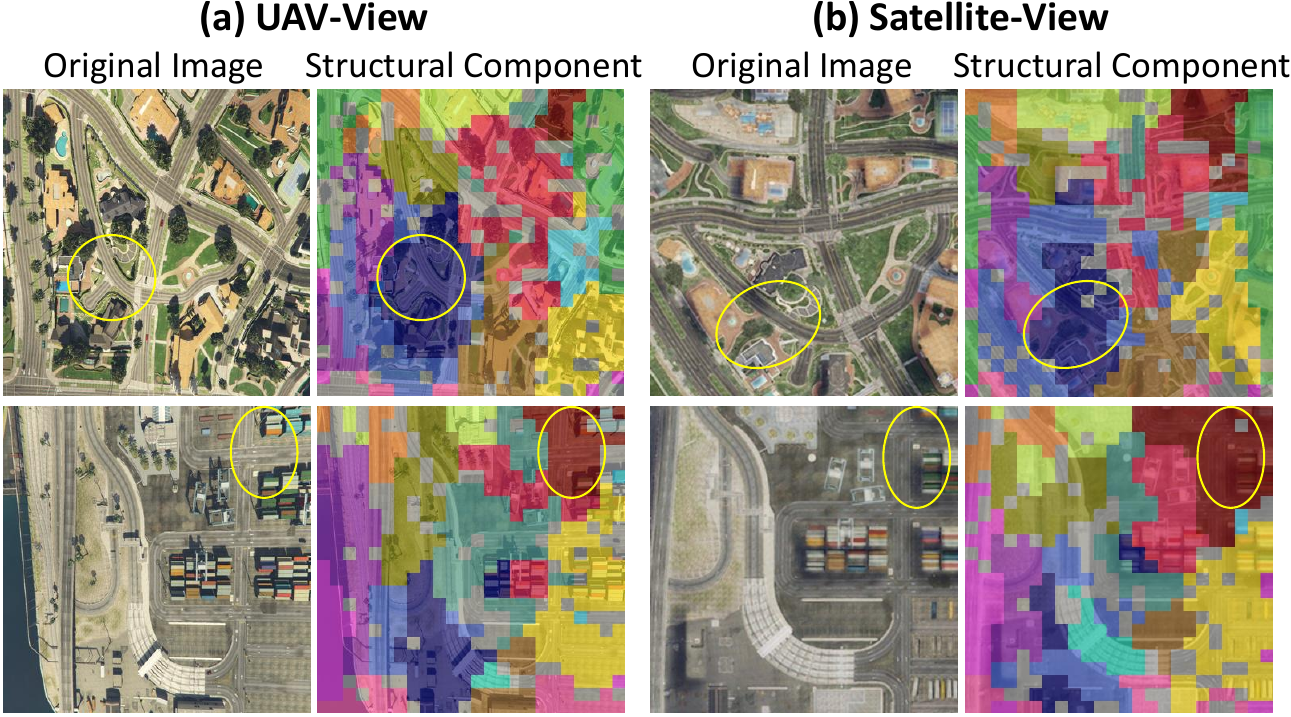}
    \caption{Latent structural components of matched UAV-satellite pairs on GTA-UAV (cross-area). Colors denote shared prototype indices, and yellow ellipses highlight corresponding regions assigned to the same component.}
    \label{fig:components}
\end{figure}
\noindent\textbf{Effect of Semantic Interactions and Spatial Relations.}
The lower part of Tab.~\ref{tab:ablation} isolates the two relations within
the full model (LSCA and SCCL fixed): semantic-only reaches $62.93\%$ R@1
and spatial-only $58.89\%$, while combining them raises R@1 to $65.80\%$. Neither alone forms a scene structure, as
semantic interactions only tell which local scene elements are alike and spatial
relations only where they are; jointly modeling both characterizes how these
elements are organized, forming the scene structure that stays distinctive
across views and drives retrieval.

\noindent\textbf{Visualization Analysis.}
To qualitatively assess whether the learned structural components
are spatially coherent within each view and comparable across views,
we examine their assignment patterns, as shown in
Fig.~\ref{fig:components}. The prototypes $\{\bm{\pi}_k\}_{k=1}^{K}$
are shared by the UAV and satellite views, providing a common
label space for comparison without requiring patch-level
correspondence. Within each view, local scene elements are grouped
into contiguous regions rather than scattered independently.
Across views, corresponding regions can receive the same component index. Specifically, the residential block in the first example
and the stacked shipping containers in the second, highlighted
by yellow ellipses, are assigned to the same component in both
views despite differences in scale and illumination.
These results provide qualitative evidence that the shared
prototypes capture meaningful structural components that remain
comparable across UAV and satellite views.

\section{Conclusion}
In this work, we revisited UAV-satellite geo-localization from a scene structure
perspective. We argued that appearance-level cues, whether aggregated globally or
selected locally, vary across views and repeat across regions, whereas how local
scene elements are organized is distinctive to a place and stable across views.
StructGeo instantiates this view by reasoning over semantic and spatial
relations, aggregating them into latent structural components, and encouraging
consistency across UAV and satellite views without explicit local correspondence.
Consistent with this argument, the largest gains across metrics arise on the cross-area setting, and ablations under a fixed backbone attribute them to
structure learning rather than a stronger backbone. While cross-view consistency
here is supervised only at the image level, we hope this structure-first,
correspondence-free perspective informs geo-localization beyond retrieval.

\section*{Acknowledgments}

This work has been funded by the National Natural Science Foundation of China under Grant 62301063.

\FloatBarrier

\clearpage
\setcounter{page}{1}

\title{
StructGeo: Beyond Element Similarity via Scene Structure Consistency for UAV-Satellite Geo-Localization\\[0.5em]
Technical Appendix
}

\author{
}
\affiliations{
}

\StructGeoMakeAppendixTitle
\vspace{-4.0em}

\noindent  This technical appendix provides additional methodological details
and experimental analyses supporting the main paper. Appendices A--E
describe the SCCL regularization loss, fusion head architecture,
dataset and evaluation protocols, metric definitions, and implementation
details. Appendix F provides detailed per-dataset comparisons.
Appendix G further evaluates StructGeo in terms of robustness across
backbones and overlap levels, sensitivity and efficiency of key design
choices, and qualitative analyses of retrieval results and the spatial coherence of latent structural components.

\appendix
\setcounter{table}{0}
\setcounter{figure}{0}
\setcounter{equation}{0}

\renewcommand{\thetable}{A\arabic{table}}
\renewcommand{\thefigure}{A\arabic{figure}}
\renewcommand{\theequation}{A\arabic{equation}}
\section{Definition of the SCCL Regularization Loss $\mathcal{L}_{\mathrm{reg}}$}
\label{app:reg}
The SCCL objective in the main paper includes a regularization
loss $\mathcal{L}_{\mathrm{reg}}$, whose detailed definition was
omitted there for brevity. It prevents degenerate prototype
assignments and consists of three terms defined on the soft
assignments $\omega_{ik}^{v}$ and prototypes $\pi_k$: a
component-usage balance term, an assignment-entropy term, and a
prototype-diversity term:
\begin{equation}
\mathcal{L}_{\mathrm{reg}}
=
\lambda_{\mathrm{bal}}\mathcal{L}_{\mathrm{bal}}
+\lambda_{\mathrm{ent}}\mathcal{L}_{\mathrm{ent}}
+\lambda_{\mathrm{div}}\mathcal{L}_{\mathrm{div}}.
\end{equation}

For a mini-batch of $B$ UAV-satellite pairs, let
$b\in\{1,\ldots,B\}$ index the pairs,
$v\in\{u,s\}$ the UAV or satellite view,
$i\in\{1,\ldots,N\}$ the patch tokens, and
$k\in\{1,\ldots,K\}$ the prototypes.
We denote by $\omega_{b,i,k}^{v}$ the soft assignment of the
$i$-th token in view $v$ of pair $b$ to prototype $k$.
The three regularization terms are defined as follows.

\paragraph{Component-usage balance.}
With the mean usage of prototype $k$ written as
$\bar{\omega}_{k}=\tfrac{1}{2BN}\sum\nolimits_{v,b,i}\omega_{b,i,k}^{v}$,
we keep all prototypes active by penalizing deviation from a uniform usage:
\begin{equation}
\mathcal{L}_{\mathrm{bal}}
=K\sum_{k=1}^{K}\Big(\bar{\omega}_{k}-\tfrac{1}{K}\Big)^{2}.
\end{equation}

\paragraph{Assignment entropy.}
To encourage confident (peaked) assignments, we minimize the mean per-token entropy, normalized by $\log K$:
\begin{equation}
\mathcal{L}_{\mathrm{ent}}
=\frac{1}{2BN\log K}
\sum_{v,b,i}\Big(-\sum_{k=1}^{K}
\omega_{b,i,k}^{v}\log\omega_{b,i,k}^{v}\Big).
\end{equation}

\paragraph{Prototype diversity.}
Writing $\bar{\bm{\pi}}_{k}$ for the $\ell_{2}$-normalized prototype
$\bm{\pi}_{k}/\|\bm{\pi}_{k}\|_{2}$, we discourage redundant prototypes:
\begin{equation}
\mathcal{L}_{\mathrm{div}}
=\frac{1}{K(K-1)}
\sum_{k\neq k'}\big(\bar{\bm{\pi}}_{k}^{\top}\bar{\bm{\pi}}_{k'}\big)^{2}.
\end{equation}

\noindent\textbf{Weights.}
We set $\lambda_{\mathrm{bal}}=0.02$, $\lambda_{\mathrm{ent}}=0.005$, and $\lambda_{\mathrm{div}}=0.01$. The whole $\mathcal{L}_{\mathrm{reg}}$ is added inside $\mathcal{L}_{\mathrm{SCCL}}$ and thus further scaled by $\lambda_{\mathrm{SCCL}}=0.05$ in the overall objective.

\section{Fusion Head Architecture}
\label{app:fusion}
The fusion head is designed to integrate global scene semantics, relation-enhanced local information, and latent structural components into a unified descriptor for UAV-satellite retrieval. Specifically, it maps the global descriptor $\bm{x}_{\mathrm{cls}}^{v}$, the relation-enhanced local representations $\bm{H}^{v}$, and the latent structural components $\bm{S}^{v}$ of view $v\in\{u,s\}$ into a common $512$-d space. The same head is used for both views. The local and component branches are attention-pooled with the class token as the query; the global branch is a plain projection.
\begin{itemize}
\item \textbf{Global branch.} $\bm{f}_{\mathrm{G}}^{v}=\bm{W}_{\mathrm{G}}\,\bm{x}_{\mathrm{cls}}^{v}$, a linear projection of the class token from $D{=}768$ to $512$.
\item \textbf{Local branch.} Attention pooling over $\bm{H}^{v}$, implemented as a $4$-head cross-attention block (query $=\bm{x}_{\mathrm{cls}}^{v}$, key/value $=\bm{H}^{v}$); the output is projected to $512$ to obtain $\bm{f}_{\mathrm{L}}^{v}$.
\item \textbf{Component branch.} The $K$ latent structural components $\bm{S}^{v}$ (dimension $D_c{=}128$) are first linearly projected to $D$; attention pooling with the same query is then applied through a second $4$-head cross-attention block, whose output is projected to $512$ to obtain $\bm{f}_{\mathrm{C}}^{v}$.
\end{itemize}
The class-token query and the key/value inputs of both cross-attention blocks are layer-normalized. The three features are fused as $\bm{z}^{v}=\operatorname{Norm}(\beta_{\mathrm{G}}\bm{f}_{\mathrm{G}}^{v}+\beta_{\mathrm{L}}\bm{f}_{\mathrm{L}}^{v}+\beta_{\mathrm{C}}\bm{f}_{\mathrm{C}}^{v})$, where $\operatorname{Norm}(\cdot)$ denotes $\ell_2$ normalization and the branch weights $\bm{\beta}=(\beta_{\mathrm{G}},\beta_{\mathrm{L}},\beta_{\mathrm{C}})=\mathrm{softmax}(\bm{\theta})$ are given by a single learnable $\bm{\theta}\in\mathbb{R}^{3}$ shared by the two views, initialized so that $\bm{\beta}=(0.5,0.25,0.25)$. The unified retrieval descriptor is $512$-dimensional and is used directly for cosine-similarity retrieval. After training, $\bm{\beta}$ converges to $(0.496, 0.256, 0.248)$, so the descriptor is not dominated by a single branch.

\section{Datasets and Evaluation Protocol}
\label{app:data}
\paragraph{GTA-UAV~\cite{appendix-ji2025game4loc}.}
A large-scale synthetic benchmark rendered from a game engine, containing
$33{,}763$ UAV images captured under diverse altitudes, viewing angles,
and scene types, together with $14{,}640$ satellite tiles. Its defining
property is partial matching: a UAV image generally covers only a fragment
of a tile, so each UAV image is annotated with a list of positive and
semi-positive tiles, together with their corresponding overlap ratios.

The released train/test splits each contain $33{,}707$ UAV images. The
cross-area split uses $15{,}683$ images for training and $18{,}024$ for
testing, while the same-area split uses $26{,}964$ for training and
$6{,}743$ for testing. Training consumes positive and semi-positive pairs,
whose annotated overlap ratios are used as weights in the Weighted InfoNCE
objective, yielding $71{,}612$ UAV-satellite training pairs in the
cross-area split. Evaluation uses positive tiles only: a UAV image is
included as a query if it has at least one positive tile, yielding $9{,}056$
cross-area and $3{,}443$ same-area queries. The gallery contains all
$14{,}640$ satellite tiles in both settings. We report R@1, R@5, AP,
SDM@3, and Dis@1.

\paragraph{XIAN-VisLoc~\cite{appendix-bi2026uav}.}
A real-world dataset collected along $21$ flight trajectories in Xi'an
and Weinan, China, containing $9{,}871$ UAV images and six satellite
maps. Specifically, $19$ trajectories and four maps are located in
Xi'an, while the remaining two trajectories and two maps are located
in Weinan. We follow the official split: Xi'an trajectories
$01$--$15$ ($6{,}913$ images) are used for training, trajectories
$16$--$19$ ($2{,}015$ images) form the same-area test set, and the two
Weinan trajectories ($943$ images) form the cross-area test set for
evaluating generalization to an unseen city. We adopt the AMS+CMS
training protocol, which combines the strict one-to-one CMS pairs with
the high-quality subset of the sliding-window AMS pairs. Evaluation is
conducted on AMS alone using the same per-flight gallery for all
methods.

\paragraph{University-1652~\cite{appendix-zheng2020university}.}
Contains UAV, satellite, ground and street images of $1{,}652$ buildings across $72$ universities. Following the standard protocol, we use only the UAV and satellite views, and the buildings are split by identity so that the $701$ training buildings and the $701$ test buildings are disjoint. Unlike the two benchmarks above, the matching is one-to-one: every UAV image has exactly one ground-truth satellite image, which makes this benchmark the well-aligned regime rather than a partial-overlap one. For U$\rightarrow$S, $37{,}855$ UAV images query a gallery of $951$ satellite images, the $701$ test buildings plus $250$ distractor buildings; for S$\rightarrow$U, $701$ satellite images query a gallery of $51{,}355$ UAV images built from the same $951$ buildings. We report R@1 and AP in both directions.

\section{Metric Definitions}
\label{app:metrics}
\paragraph{R@$K$ and AP.} Standard retrieval metrics. R@K is the fraction of queries for which at least one ground-truth
gallery item appears within the top-$K$ retrieved results; AP denotes the (mean) average precision over all queries.

\paragraph{SDM@$K$~\cite{appendix-ji2025game4loc}.}
A rank-weighted, spatial-distance-based matching score over the top-$K$ retrieved tiles; higher is better. Let $d_{r}$ be the Euclidean geographic distance between the query location and the $r$-th retrieved tile ($r=1,\dots,K$), and $s=10^{-3}$ a scale factor. Then
\begin{equation}
\mathrm{SDM}@K
=\frac{\sum_{r=1}^{K}(K-r+1)\,e^{-s\,d_{r}}}
      {\sum_{r=1}^{K}(K-r+1)}.
\end{equation}
Higher-ranked and geographically closer retrievals contribute more, and the score lies in $(0,1]$, reaching $1$ when all top-$K$ tiles coincide with the query location.

\paragraph{Dis@$K$.} The mean geographic distance error (in meters) of the top-$K$ retrieved tiles, $\mathrm{Dis}@K=\frac{1}{K}\sum_{r=1}^{K}d_{r}$; lower is better. We report Dis@1 in the main paper.

\paragraph{Contiguity.}
A measure of how spatially organized a grouping of local scene elements is, used
in the visualization analysis of the main paper. Let
$a\in\{1,\dots,K\}^{H'\times W'}$ be the assignment map that labels each element
with its latent structural component (StructGeo) or object slot (InfoGeo~\cite{appendix-zhang2026infogeo}), and
let $\mathcal{G}_k$ be the set of elements assigned to group $k$ with
$n_k=|\mathcal{G}_k|$. Denoting by $c_k$ the size of the largest $4$-connected
region within $\mathcal{G}_k$, the observed largest-region share is the
size-weighted average
\begin{equation}
b(a)=\sum_{k}\frac{n_k}{\sum_{j}n_j}\cdot\frac{c_k}{n_k},
\end{equation}
where groups with $n_k<4$ are discarded. Since $b(a)$ is maximized by the
degenerate grouping that places every element in a single group, we correct it
by the value obtained when the same labels are randomly permuted over the grid,
which preserves the group-size distribution but destroys the spatial
arrangement. With $\bar{b}=\mathbb{E}_{\pi}[b(\pi(a))]$ estimated from $8$
random permutations, contiguity is defined as
\begin{equation}
\mathrm{Contig}(a)=\frac{b(a)-\bar{b}}{1-\bar{b}},
\end{equation}
so that $1$ indicates that every group forms a single connected region and $0$
indicates no more clustering than chance under the same group sizes; negative
values are possible when a grouping is more scattered than a random arrangement.
All assignment maps are compared on a common $24\times24$ grid with $K=16$.
Specifically, InfoGeo's original $32\times32$ slot map is majority-pooled to $24\times24$ before evaluation, ensuring that the comparison reflects only the learned grouping strategy rather than differences in spatial resolution.

\section{Additional Implementation Details}
\label{app:impl}
We use DINOv3~\cite{appendix-simeoni2025dinov3} ViT-B/16 with $384\times384$ inputs ($N=576$ patch tokens), feature dimension $D=768$, and component dimension $D_c=128$. S$^2$Graph uses two layers with four attention heads; LSCA uses $K=16$ prototypes. The patch-to-prototype assignment temperature in LSCA is $\tau_c=0.10$, the component-level contrastive temperature in SCCL is $\tau_{\mathrm{sc}}=0.07$, and the weight of the structural component consistency loss is $\lambda_{\mathrm{SCCL}}=0.05$. The image-level objective is Weighted InfoNCE with weighting factor $k=5$ and a learnable logit scale initialized to $\log(1/0.07)$. Models are trained for $25$ epochs with AdamW (weight decay $0.01$), batch size $128$, initial learning rate $5\times10^{-5}$, and cosine decay with a $0.5$-epoch warm-up, using mixed precision, gradient checkpointing, gradient-value clipping at $100$, and a fixed seed of $1$. Training runs on two $24$\,GB NVIDIA RTX 4090 GPUs, with the batch split evenly between them.
\begin{table}[t]
\centering
\setlength{\tabcolsep}{1mm}
\resizebox{\columnwidth}{!}{
\begin{tabular}{llccccc}
\toprule
Backbone & Method
& R@1$\uparrow$ & R@5$\uparrow$ & AP$\uparrow$ & SDM@3$\uparrow$ & Dis@1 (m)$\downarrow$ \\
\midrule
\multirow{2}{*}{ViT-B/16}
 & Baseline   & 56.74 & 82.63 & 67.73 & 77.09 & 351.03 \\
 & StructGeo  & 63.83 & 86.12 & 73.47 & 77.25 & 315.16 \\
\midrule
\multirow{2}{*}{DINOv2 ViT-B/14}
 & Baseline   & 56.36 & 82.35 & 67.37 & 74.47 & 363.30 \\
 & StructGeo  & 62.14 & 87.27 & 72.82 & 76.96 & 308.61 \\
\midrule
\multirow{2}{*}{DINOv3 ViT-B/16}
 & Baseline   & 58.60 & 84.43 & 69.63 & 78.55 & 319.14 \\
 & StructGeo  & \textbf{65.80} & \textbf{89.43} & \textbf{75.87} & \textbf{80.11} & \textbf{253.03} \\
\bottomrule
\end{tabular}}
\caption{Robustness to the backbone on GTA-UAV (cross-area). Each baseline follows the Game4Loc training pipeline with the corresponding backbone and retrieves using only the class token. The best results are highlighted in bold.}
\label{tab:backbone}
\end{table}

\paragraph{Training-time data augmentation.}
Before being fed into the shared visual encoder, the UAV and
satellite images are independently augmented during training
to improve robustness to cross-view photometric and orientation
variations. The two views receive the same photometric pipeline:
JPEG compression with quality 90--100 ($p{=}0.5$), color jitter
of brightness, contrast, saturation and hue, all with strength
0.15 ($p{=}0.5$), either advanced blur or sharpening
($p{=}0.3$), and either grid dropout or coarse dropout
($p{=}0.3$). They are further flipped horizontally together
with probability 0.5 and normalized with the backbone
statistics. The two views differ only in the $90^\circ$ random
rotation: it is applied to the UAV image, whereas the satellite
image is rotated only in the cross-area setting.

\section{Detailed Per-Dataset Comparison}
\label{app:cmp}
This section provides a detailed metric-wise discussion of the
state-of-the-art comparisons reported in the main paper.
\paragraph{GTA-UAV.}
Under the cross-area setting StructGeo improves over the second-best value of every metric: $65.80$ vs.\ $61.21$ R@1 ($+4.59$), $89.43$ vs.\ $83.59$ R@5 ($+5.84$), $75.87$ vs.\ $70.66$ AP ($+5.21$), $80.11$ vs.\ $76.35$ SDM@3 ($+3.76$), and $253.03$\,m vs.\ $342.05$\,m Dis@1, a reduction of $89.02$\,m ($26.0\%$).
Under the same-area setting, StructGeo reaches $89.75$ R@1, $98.75$ R@5 and $93.83$ AP against $84.95$, $97.59$ and $90.15$ for the second-best method ($+4.80$, $+1.16$ and $+3.68$), and lowers Dis@1 from $149.07$\,m to $116.58$\,m ($-32.49$\,m, $21.8\%$).

\paragraph{XIAN-VisLoc.}
The margins on this real-world benchmark are the largest of the three.
Under the cross-area setting, StructGeo reaches $81.76$ R@1 and
$66.35$ AP, surpassing the second-best results of $55.89$ and $45.08$
by $25.87$ and $21.27$ points, respectively. It also reduces Dis@1
from $632.05$\,m to $285.42$\,m, a reduction of $346.63$\,m
($54.8\%$). Under the same-area setting, StructGeo achieves $76.23$
R@1 and $77.98$ AP, improving the second-best results by $2.09$ and
$5.27$ points, and lowers Dis@1 from $216.49$\,m to $175.66$\,m
($-40.83$\,m, $18.9\%$). These results demonstrate the effectiveness
of StructGeo under both evaluation settings, with particularly large
gains in the cross-area setting.

\paragraph{University-1652.}
StructGeo reaches $94.75$ R@1 and $95.62$ AP on U$\rightarrow$S, and $96.29$ R@1 and $94.06$ AP on S$\rightarrow$U, against $93.62$, $94.61$, $96.01$ and $93.29$ for the corresponding second-best values ($+1.13$, $+1.01$, $+0.28$ and $+0.77$).
This benchmark is close to saturation, so the absolute margins are
correspondingly small in this near-saturated regime.
\begin{table}[t]
\centering
\setlength{\tabcolsep}{1mm}
\begin{tabular}{llccc}
\toprule
Overlap Level & Method & R@1$\uparrow$ & AP$\uparrow$ &
Dis@1 (m)$\downarrow$ \\
\midrule
\multirow{3}{*}{Low Overlap}
& Baseline  & \underline{49.92} & \underline{62.97} & \underline{329.4} \\
& InfoGeo   & 47.63 & 60.84 & 379.8 \\
& StructGeo & \textbf{56.81} & \textbf{69.74} & \textbf{275.9} \\
\midrule
\multirow{3}{*}{Medium Overlap}
& Baseline  & \underline{56.05} & \underline{67.68} & \underline{342.1} \\
& InfoGeo   & 53.40 & 64.84 & 396.7 \\
& StructGeo & \textbf{64.09} & \textbf{74.24} & \textbf{264.1} \\
\midrule
\multirow{3}{*}{High Overlap}
& Baseline  & \underline{69.85} & \underline{78.24} & \underline{285.9} \\
& InfoGeo   & 68.19 & 76.57 & 349.0 \\
& StructGeo & \textbf{76.54} & \textbf{83.64} & \textbf{218.3} \\
\bottomrule
\end{tabular}
\caption{Performance under different overlap levels on GTA-UAV
(cross-area). Queries are divided into low-, medium-, and high-overlap
groups according to their maximum annotated overlap ratio with the
ground-truth satellite tiles. These results come from a separate inference pass and differ marginally from the full test-set results. Best results are highlighted in bold,
and second-best results are underlined.}
\label{tab:partial_matching}
\end{table}
\begin{table}[t]
\centering
\setlength{\tabcolsep}{1mm}
\begin{tabular}{cccccc}
\toprule
$K$ & R@1$\uparrow$ & R@5$\uparrow$ & AP$\uparrow$ &
SDM@3$\uparrow$ & Dis@1 (m)$\downarrow$ \\
\midrule
4  & 65.04 & 88.70 & 75.16 & 79.89 & 254.77 \\
8  & 64.60 & 89.02 & 74.89 & 79.59 & 274.54 \\
16 (ours) & \textbf{65.80} & \textbf{89.43} &
\textbf{75.87} & 80.11 & \textbf{253.03} \\
32 & 64.62 & 88.89 & 75.04 & \textbf{80.21} & 256.29 \\
64 & 63.74 & 88.09 & 74.11 & 80.01 & 257.74 \\
\bottomrule
\end{tabular}
\caption{Sensitivity to the number of prototypes $K$ on GTA-UAV
(cross-area). The best results are highlighted in bold.}
\label{tab:k_sweep}
\end{table}
\begin{table}[t]
\centering
\setlength{\tabcolsep}{1mm}
\begin{tabular}{cccccc}
\toprule
$\lambda_{\mathrm{SCCL}}$ & R@1$\uparrow$ & R@5$\uparrow$ &
AP$\uparrow$ & SDM@3$\uparrow$ & Dis@1 (m)$\downarrow$ \\
\midrule
0     & 64.09 & 87.51 & 74.11 & 79.73 & 267.45 \\
0.01  & 65.24 & 89.15 & 75.44 & \textbf{80.16} & 250.63 \\
0.05 (ours) & \textbf{65.80} & \textbf{89.43} &
\textbf{75.87} & 80.11 & 253.03 \\
0.1   & 64.79 & 89.07 & 75.06 & 80.00 & 245.32 \\
0.2   & 64.23 & 88.39 & 74.62 & 79.73 & \textbf{244.64} \\
0.5   & 63.35 & 88.38 & 73.93 & 78.86 & 271.12 \\
\bottomrule
\end{tabular}
\caption{Sensitivity to the SCCL weight $\lambda_{\mathrm{SCCL}}$ on
GTA-UAV (cross-area). The best results are highlighted in bold.}
\label{tab:lambda_sweep}
\end{table}
\begin{table}[t]
\centering
\setlength{\tabcolsep}{1mm}
\begin{tabular}{cccccc}
\toprule
Layers & R@1$\uparrow$ & R@5$\uparrow$ & AP$\uparrow$ &
SDM@3$\uparrow$ & Dis@1 (m)$\downarrow$ \\
\midrule
1 & 64.43 & 88.54 & 74.71 & \textbf{80.18} & 254.13 \\
2 (ours) & \textbf{65.80} & \textbf{89.43} & \textbf{75.87} &
80.11 & \textbf{253.03} \\
3 & 65.15 & 88.64 & 75.23 & 79.75 & 264.13 \\
\bottomrule
\end{tabular}
\caption{Sensitivity to the number of S$^2$Graph layers on GTA-UAV
(cross-area). The best results are highlighted in bold.}
\label{tab:s2graph_depth}
\end{table}
\begin{table}[t]
\centering
\begin{tabular}{cccc}
\toprule
Model & \#Params & FLOPs & Latency (ms) \\
\midrule
DINOv3 baseline & 86.0M & 49.7G & 6.4 \\
StructGeo (full) & 101.2M & 55.2G & 8.8 \\
\bottomrule
\end{tabular}
\caption{Efficiency comparison between the DINOv3 class-token baseline and full StructGeo at inference ($384\times384$ input, batch size $1$, single RTX 4090, FP32). Parameters and FLOPs cover the modules executed at test time; the baseline count includes the linear projection that produces its $512$-d descriptor. Following common practice, FLOPs are counted as multiply-accumulate operations.}
\label{tab:eff}
\end{table}
\section{Additional Experiments and Analyses}
\label{app:exp}
This section further evaluates StructGeo from three complementary
aspects: robustness across backbones and overlap levels, sensitivity
and efficiency of key design choices, and qualitative analyses of
retrieval results and latent structural components. Unless otherwise
stated, all experiments in this section use the GTA-UAV cross-area
setting, and the baseline follows the Game4Loc~\cite{appendix-ji2025game4loc}
training pipeline, retrieving with the class token only.
\subsection{Robustness to the Backbone}
\label{app:backbone}
To verify that the improvements come from the proposed method rather than from a specific or stronger backbone, Tab.~\ref{tab:backbone} reports full GTA-UAV cross-area results when StructGeo and its class-token baseline are trained on three different backbones (ViT-B/16, DINOv2 and DINOv3). The gain is consistent in every case: $+7.09$ R@1, $+5.74$ AP and $-35.87$\,m Dis@1 on ViT-B/16, $+5.78$ R@1, $+5.45$ AP and $-54.69$\,m on DINOv2~\cite{appendix-oquab2024dinov2}, and $+7.20$ R@1, $+6.24$ AP and $-66.11$\,m on DINOv3. StructGeo also improves R@5 on all three ($+3.49$, $+4.92$ and $+5.00$), so the effect is not tied to one pre-training.
Moreover, both weaker-backbone variants already surpass the DINOv3 class-token baseline ($58.60\%$ R@1) and the best prior method (PAUL~\cite{appendix-li2026paul}, $61.21\%$ R@1): StructGeo reaches $63.83\%$ R@1 with ViT-B/16 and $62.14\%$ with DINOv2, without using the strongest pre-training. These consistent improvements indicate that the gains are not merely
attributable to stronger backbone pre-training.

\subsection{Effect of Overlap Level}
\label{app:overlap}
Since UAV-satellite pairs may share only partial spatial content, we
analyze retrieval performance across different overlap levels to assess
whether StructGeo remains effective under varying degrees of partial
matching.

GTA-UAV provides an overlap ratio for each annotated positive or
semi-positive UAV-satellite pair. For a query $q$ with ground-truth positive set $\mathcal{P}_q$ and annotated overlap ratios $w_{qg}$, we take
\begin{equation}
o_q=\max_{g\in\mathcal{P}_q} w_{qg},
\end{equation}
where $o_q$ denotes the overlap with the most complete valid reference.
We then sort all $9{,}056$ cross-area test queries by $o_q$ into three
nearly equal-sized groups. The low, medium and high groups contain $3019$, $3019$ and $3018$ queries, with $o_q\in[0.39,0.44]$, $(0.44,0.52]$ and $(0.52,0.77]$ and mean overlap ratios of $0.41$, $0.48$, and $0.58$, respectively.
Two properties keep the comparison fair. The grouping uses annotations only, never a model's retrieval result, so it is identical for the three methods. Only the official positives enter the evaluation; the semi-positive pairs are a training-time signal and are excluded here. Every group is evaluated against the full gallery of $14{,}640$ tiles with the metric code used for the main tables, so all three methods are compared under identical evaluation conditions.

Tab.~\ref{tab:partial_matching} reports the retrieval performance of the three groups. As the overlap increases, all methods achieve substantially higher R@1 and AP, confirming that limited shared content makes cross-view retrieval more challenging. StructGeo consistently outperforms both the class-token baseline and InfoGeo across all three groups. Compared with the baseline, it improves R@1 by $6.89$, $8.04$, and $6.69$ points and reduces Dis@1 by $53.5$, $78.0$, and $67.6$\,m under low, medium, and high overlap, respectively. These consistent improvements demonstrate that scene structure learning remains effective across different degrees of partial matching, including challenging low-overlap cases.

\subsection{Sensitivity to the Number of Prototypes $K$}
\label{app:kappa}
The number of prototypes $K$ controls the granularity of the latent structural representation. We therefore evaluate different values of $K$ on GTA-UAV under the cross-area setting in Tab.~\ref{tab:k_sweep} to justify the default choice used in the main experiments. Performance remains relatively stable from $K=4$ to $K=32$, with R@1 varying within $1.20$ points. Increasing $K$ to $64$ yields the lowest R@1 of $63.74$, while providing no improvement on the other metrics. We therefore adopt $K=16$, which achieves the best overall performance.

\subsection{Sensitivity to the SCCL Weight $\lambda_{\mathrm{SCCL}}$}
\label{app:lambda}
The weight $\lambda_{\mathrm{SCCL}}$ controls the balance between image-level retrieval and component-level consistency learning. We therefore evaluate different values on GTA-UAV under the cross-area setting in Tab.~\ref{tab:lambda_sweep} to determine an appropriate balance. Performance varies smoothly over a wide range of $\lambda_{\mathrm{SCCL}}$: small weights provide weak cross-view constraints for structural components, whereas large weights make the component-level objective dominate the image-level retrieval loss, causing degradation at $\lambda_{\mathrm{SCCL}}=0.5$. We therefore set $\lambda_{\mathrm{SCCL}}=0.05$ in the main experiments.
\begin{figure*}[!t]
    \centering
    \includegraphics[width=\textwidth]{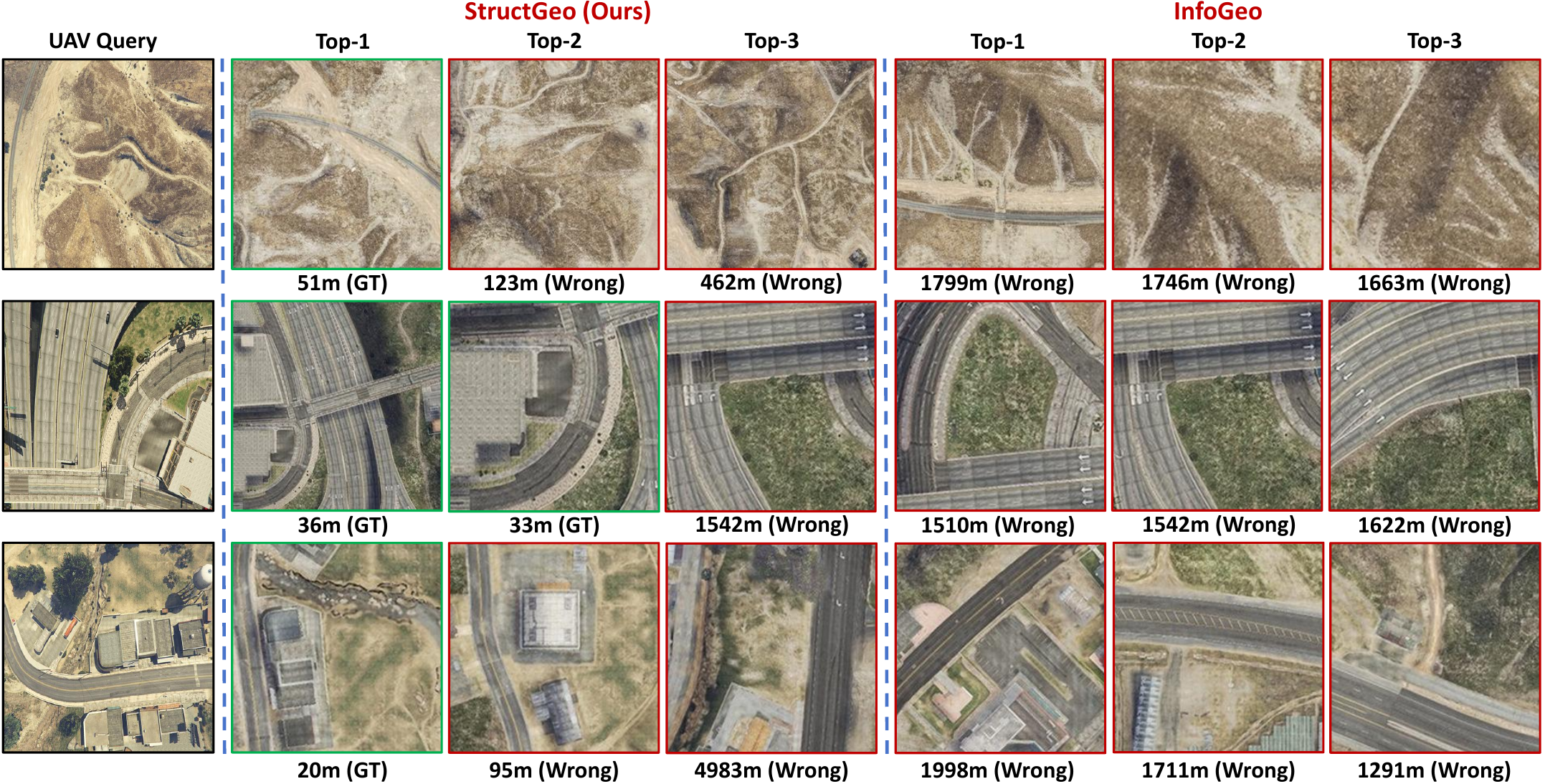}
    \caption{Qualitative comparison of top-3 retrieval results on GTA-UAV
    under the cross-area setting. For each UAV query, we show the three
    highest-ranked satellite tiles retrieved by StructGeo and InfoGeo.
    Green borders indicate ground-truth positives (GT), red borders
    indicate incorrect retrievals (Wrong), and the value below each tile
    denotes its geographic distance to the query location. StructGeo
    retrieves a ground-truth positive at rank 1 for every query, whereas
    InfoGeo retrieves visually similar but geographically distant regions.}
    \label{fig:cases}
\end{figure*}
\begin{figure}[t]
    \centering
    \includegraphics[width=\columnwidth]{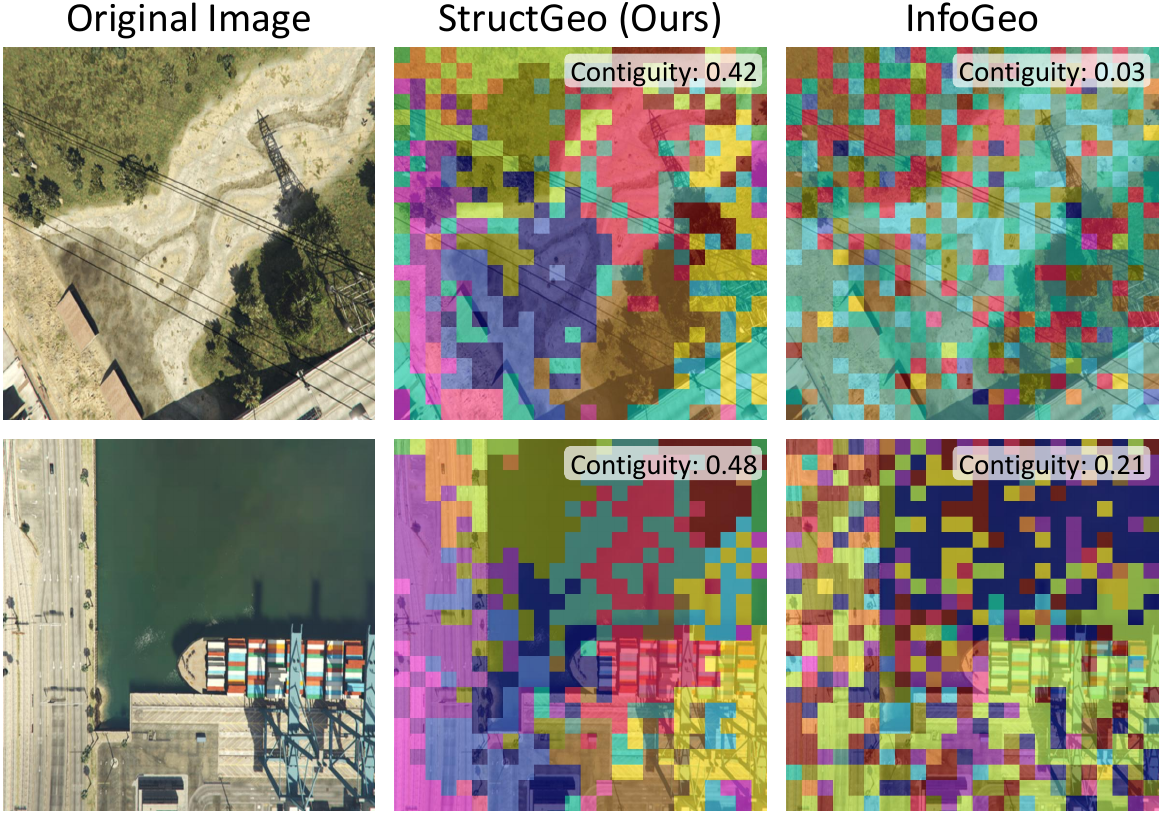}
    \caption{Assignment of local scene elements of a UAV query (left) to $K{=}16$
groups: the latent structural components of StructGeo (middle) and the object
slots of InfoGeo (right).}
    \label{fig:visualization}
\end{figure}
\subsection{Effect of S$^2$Graph Depth}
\label{app:depth}
The depth of S$^2$Graph determines the number of iterative relation-refinement steps. To justify the two-layer design used in the main experiments, Tab.~\ref{tab:s2graph_depth} compares different numbers of S$^2$Graph layers. Compared with one layer, two layers improve R@1, R@5, and AP while slightly reducing Dis@1, indicating that re-inferring relations from relation-enhanced representations benefits scene structure modeling. Increasing the depth to three brings no further improvement and increases the localization error. We therefore adopt a two-layer S$^2$Graph, which achieves the best overall performance.

\subsection{Efficiency Analysis}
\label{app:eff}
To quantify the inference overhead introduced by scene structure learning, Tab.~\ref{tab:eff} compares StructGeo with the DINOv3 class-token baseline over the deployed inference path. Relative to the baseline, StructGeo increases the parameter count from $86.0$M to $101.2$M ($+17.7\%$), the computational cost from $49.7$ to $55.2$ GFLOPs ($+11.1\%$), and the per-image latency from $6.4$ to $8.8$\,ms. The additional parameters mainly arise from S$^2$Graph and the fusion head, whereas the $K=16$ prototypes in LSCA contain only $2048$ parameters. SCCL is used only during training and therefore introduces no inference overhead. Moreover, the $512$-dimensional retrieval descriptor leaves gallery storage and retrieval costs unchanged.

\subsection{Qualitative Retrieval Comparison}
\label{app:cases}
To qualitatively examine whether StructGeo can distinguish geographically
different locations with highly similar overall visual appearances, we compare
its retrieval results with those of InfoGeo~\cite{appendix-zhang2026infogeo} on three
challenging cross-area queries. As shown in Fig.~\ref{fig:cases}, the retrieved
candidates often resemble the UAV queries in terrain, road geometry,
vegetation, or color distribution. However, although these candidates are
visually similar as a whole, they differ in the arrangement and spatial
relationships of scene elements. StructGeo consistently retrieves a
ground-truth positive at rank~1, with distances of 51, 36, and 20\,m,
respectively, and retrieves an additional positive at rank~2 in the middle
example. In contrast, InfoGeo tends to retrieve visually similar but
structurally inconsistent locations, none of which is a ground-truth positive
among its top-3 results, with distances ranging from 1.3 to 2.0\,km. These cases show that StructGeo can identify the ground-truth location
from visually similar candidates by capturing more consistent scene
structures.

\subsection{Visualization of Spatially Coherent Assignments}
\label{app:visualization}

To further examine the spatial organization of learned representations,
we compare StructGeo with the local cue-based method InfoGeo~\cite{appendix-zhang2026infogeo},
as shown in Fig.~\ref{fig:visualization}.
Each local scene element is colored by its assigned latent component in
StructGeo or object slot in InfoGeo.
StructGeo produces more spatially coherent assignments, with contiguity
values of $0.42$ and $0.48$ in the illustrated examples, compared with
$0.03$ and $0.21$ for InfoGeo.
Here, contiguity measures how much of each group falls in one connected
region, corrected for the group-size distribution.
We further evaluate this property on $300$ randomly selected test images.
The average contiguity is $0.410\pm0.064$ for StructGeo components and
$0.085\pm0.100$ for InfoGeo slots, with StructGeo achieving higher
contiguity on $99.0\%$ of the images.
These results demonstrate that LSCA aggregates local cues into compact
structural components that better capture the spatial organization
of scene elements.

\FloatBarrier

\end{document}